\documentclass[10pt,a4paper,twocolumn]{article}
\usepackage[T1]{fontenc}
\usepackage[utf8]{inputenc}
\usepackage[margin=1in,bottom=27mm]{geometry}
\usepackage[protrusion=false]{microtype}
\usepackage{amsmath,amssymb,amsthm}
\usepackage{newtxtext,newtxmath}
\usepackage{graphicx,booktabs,float}
\usepackage{import}
\usepackage{algorithm}
\usepackage{algpseudocode}
\usepackage{needspace}
\usepackage{tikz}
\usetikzlibrary{arrows.meta,positioning}
\usepackage[numbers,sort&compress]{natbib}
\usepackage{xurl}
\usepackage{titlesec}
\usepackage[hidelinks]{hyperref}

\titleformat{\section}{\large\bfseries}{\thesection}{.75em}{}
\titleformat{\subsection}{\normalsize\bfseries}{\thesubsection}{.75em}{}
\titlespacing*{\section}{0pt}{2ex plus .5ex minus .2ex}{1ex}
\titlespacing*{\subsection}{0pt}{1.5ex plus .4ex minus .2ex}{.8ex}
\titlespacing*{\paragraph}{0pt}{1.2ex plus .3ex minus .2ex}{.7em}

\theoremstyle{definition}

\theoremstyle{plain}
\newtheorem{theorem}{Theorem}

\providecommand{\Description}[1]{}

\IfFileExists{preprint/paper.tex}{}{}

\title{A Black-box Test for Assessing Concept Learning in LLMs}
\author{Oliver Niggemann\\[3pt]
  \normalsize Professorship for Computer Science in Mechanical Engineering\\
  \normalsize Helmut Schmidt University\\
  \normalsize Hamburg, Germany}
\date{}
\hypersetup{
  pdftitle={A Black-box Test for Assessing Concept Learning in LLMs},
  pdfauthor={Oliver Niggemann},
  pdfkeywords={language models, behavioral evaluation, state merging,
    automata learning, concept assurance, interpretability}
}

\begin{document}
\twocolumn[{
\begin{@twocolumnfalse}
\maketitle
\begin{abstract}
\noindent A key to understanding and trusting large language models (LLMs) is whether they have learned reusable concepts. Are concepts expressed consistently across different prompts, or do apparent regularities depend on particular words and formulations? White-box approaches such as probing investigate internal representations. They require internal access, and large-scale analyses can be computationally demanding. This paper presents a new black-box approach based on model answers. It introduces a test algorithm for assessing evidence of consistent concept expression across prompts. Such evidence can contribute to assessing concept learning. While it does not establish how concepts were acquired during training or how they are stored internally, it leverages human trust in learned models. We examined this approach in two large experimental campaigns involving Llama models with 3 and 8 billion parameters: 100 propositions concerning northern Germany and 100 European food concepts.

\end{abstract}
\vspace{4pt}
\vspace{16pt}
\end{@twocolumnfalse}
}]

\section{Introduction}
\label{sec:introduction}

To trust large language models (LLMs) beyond familiar examples, we need evidence that they have learned stable, reusable concepts internally. These concepts should support consistent responses when prompts and wording change. Convincing answers alone are insufficient, since they can depend on familiar words or prompt patterns \citep{ribeiro2020checklist,li2023counterfactual,zhao2024syntheval}. We therefore investigate whether model answers provide consistent behavioral evidence of internally learned concepts.

Methods that analyze model activations investigate how concepts are represented or used internally \citep{gurnee2024space,ghandeharioun2024patchscopes,weber2024taskspaces,feng2025propositional}. Probing, for example, tests whether a property can be predicted from these activations. Such analyses require internal access, and large-scale studies can be computationally demanding \citep{gao2025scaling}. Their conclusions also depend on the selected activations and controls. High probe accuracy establishes that a property can be recovered, not that the model uses it \citep{hewitt2019control,belinkov2022probing,huang2024ravel}.

When internal access is unavailable, black-box behavioral tests such as CheckList assess whether model predictions respond as expected to controlled input changes \citep{ribeiro2020checklist}. We ask a complementary question: can a specified concept be recognized consistently across differently worded answers, and which recurring answer patterns support this recognition? Here, recognition concerns whether an answer expresses the concept, not whether it affirms a statement about it. A useful assessment must test these patterns on new questions and compare them with simpler explanations based on repeated words. This goes beyond checking response consistency by asking which patterns carry concept information. It provides observable evidence relevant to concept learning without establishing how concepts are stored internally.

We introduce \textbf{TRACE} (\emph{Trace-based Assessment of Concept Evidence}), a new black-box test for evidence of persistently learned concepts in LLMs. We compress a subset of the answer word sequences into a compact automaton without concept labels. Words label transitions between states. Recurring concepts may then be reflected in recurring states or state sequences. We use machine learning to predict concept presence in new answers from the states and paths visited in the automaton. TRACE assesses prediction quality and repeatability across answer samples from the same fixed LLM. Reliable, repeatable prediction provides evidence that the automaton retains concept information across answers, not proof of internal neural storage.

The first two research questions ask which parts of the answer paths support concept recognition. The third asks how to assess its reliability:
\begin{description}
  \item[RQ1: Behavioral-state localization.] \hfill\\
  Can one or a few merged automaton states predict whether concept \(c\) occurs in unseen answers? Does recognition remain reliable across reconstructions of the same model?
  \item[RQ2: States along answer paths.] \hfill\\
  Does combining visited states improve concept-presence prediction over individual states? Separately, does preserving their order improve prediction over the same states in randomly changed order?
  \item[RQ3: Black-box test for concept evidence.] \hfill\\
  Can users apply our new TRACE test (Algorithm~\ref{alg:binary_learning}) with only prompt--answer access to assess reliable concept recognition with a predefined error bound? Can TRACE distinguish failed criteria from insufficient evidence?
\end{description}

Our main contribution is TRACE, a black-box test for evidence of consistent and persistent learned concepts in LLMs. It distinguishes reliable and repeatable recognition (L1), an additional gain from combining states (L2), and a further gain over predefined text-based predictors (L3). It reports the highest supported level, or \emph{none} when no qualifying evidence is found. Missing data and uncertain results remain undecided.

For this, we developed External State Merging for Language Concept Discovery (ESM-LCD) as preprocessing for TRACE. A Prefix Tree Acceptor (PTA) represents observed answer sequences as paths, with words labeling transitions and common prefixes sharing states. ESM-LCD compresses this tree by ranking possible merges using observed continuations and applying established statistical compatibility checks \citep{carrasco1999learning,niggemann2012learning}. This adapts PTA learning to free-form LLM answers and provides recurring states and paths for concept analysis.

We prove that compression of the automaton preserves all observed answer paths without introducing ambiguous transitions. We also bound the probability of incorrect TRACE conclusions about prediction performance caused by finite answer samples under stated assumptions. These guarantees concern the representation and statistical decisions, not the correctness of automatic answer labels.

We implement TRACE and its evaluation workflow as an automated toolchain for high-performance computing (HPC). It includes concept-based question generation, answer collection, and TRACE reporting. The workflow requires no answer-by-answer human annotation.

An earlier campaign examined 100 propositions about northern Germany. Our subsequent evaluation covers 100 European food concepts and two LLMs, using 208,000 questions and 1,248,000 answers. It uses the concepts assigned to the questions as labels (Section~\ref{sec:protocol}). Under the prespecified L1--L3 scale, all 200 model--concept cases reach L1, 141 also reach L2, and one reaches L3. Few states carry concept information, and combining states or retaining local order improves recognition.

Section~\ref{sec:related} reviews related methods. Section~\ref{sec:method} explains the core method. Section~\ref{sec:evaluation} presents the experimental design, empirical results, their interpretation, and theoretical guarantees. Section~\ref{sec:conclusion} summarizes the findings and limits.

\section{Related Work}
\label{sec:related}

Concept analysis differs in what researchers can observe and what their tests establish. We compare methods using internal activations, generated answers, or learned automata. The review emphasizes peer-reviewed work from 2023--2026 and retains foundational studies of automaton learning and test validity.

\paragraph{World-state and concept probing.}
Probes predict a known property, such as a board position or a fact about an entity, from a model's internal activations \citep{toshniwal2022chess,li2023emergent,feng2025propositional}. Intervention methods then test whether changing those activations changes the model's output \citep{ghandeharioun2024patchscopes}. RAVEL tests whether attributes can be changed separately, addressing how concepts are distributed within the neural representation \citep{huang2024ravel}. These methods provide evidence about model internals that answer-only tests cannot supply.

Concept analysis need not require supervised probes. Sparse autoencoders learn features that reconstruct activations using only a few active features at a time \citep{huben2024sae,gao2025scaling}, although these features need not form unique units of analysis \citep{leask2025canonical}. More recent work learns interpretable subspaces without concept labels \citep{huang2026subspaces}. Concept Bottleneck Large Language Models instead introduce an explicit concept layer into the model \citep{sun2025bottleneck}. Unsupervised discovery and explicit concept representations therefore already exist. The difference in our setting is access: we analyze answers from an unchanged LLM, not its activations or an architecture designed around concepts.

\paragraph{Evidence from generated outputs.}
Answer-only methods already test whether model behavior is consistent across changes in wording. Multisense Consistency compares responses across paraphrases and translations \citep{ohmer2024multisense}. ConsistencyChecker applies reversible transformations to text or code and checks agreement after the transformations, without a manually annotated reference corpus \citep{hong2025consistency}. Semantic entropy groups sampled answers by meaning and measures uncertainty between those groups. Its discrete version requires neither activations nor output probabilities \citep{farquhar2024semantic}. These methods assess consistency or uncertainty. They do not identify which recurring patterns within an answer support recognition of a specified concept.

Known rules permit stronger tests of generated sequences. \citet{vafa2024world} compare continuations against a reference deterministic finite automaton (DFA), testing whether the model treats equivalent histories alike and distinguishes different world states. Adversarial chess sequences can expose violations of known rules \citep{balogh2026adversarial}. Without a reference automaton, Cognitive Interpretability compares observed behavior with predefined explanations of binary-sequence generation \citep{bigelow2024dynamics}. These approaches establish important precedents for black-box analysis. Free-form answers pose a different problem: the true states are unknown, and consistent answers do not by themselves show where concept information occurs in a learned representation of those answers.

\paragraph{Probe validity and behavioral controls.}
A successful predictor may exploit patterns other than the intended concept. Probe control tasks address this problem by comparing performance on meaningful and unrelated labels \citep{hewitt2019control,belinkov2022probing}. Recent sanity checks also show that some neuron-explanation metrics fail to penalize missing or additional concepts appropriately \citep{oikarinen2025evaluating}. For answer-only evaluation, CheckList and SynthEval use controlled inputs to test specific capabilities \citep{ribeiro2020checklist,zhao2024syntheval}. Counterfactual tests expose dependence on familiar formulations \citep{li2023counterfactual}. These findings motivate testing both changed wording with preserved content and changed content with similar wording. They also motivate comparing automaton-based prediction with prediction directly from answer words, rather than assuming that compression captures meaning.

\begingroup
\emergencystretch=1em
\paragraph{Automaton learning.}
Automata represent sequence histories through states. Myhill--Nerode theory distinguishes histories when the same continuation is accepted after one but rejected after the other \citep{nerode1958linear}. Active learning discovers such distinctions through queries and counterexamples \citep{angluin1987learning}. Neural extraction methods use recurrent-network states, next-symbol probabilities, or sequence scores to construct automata approximating a model \citep{weiss2018extracting,weiss2019weighted,ayache2019blackboxes}. \citet{mayr2023congruence} learn probabilistic automata by querying next-symbol distributions. \citet{bhattamishra2026support} study recovery of the strings a language model permits. Their learner uses information about allowed next symbols, acceptance queries, and conditional samples. These interfaces provide more information than a collection of generated answers. Their guarantees concern reproduction of model behavior, not recognition of concepts in free-form text.

\endgroup
Passive learning builds automata from observed sequences, enabling anomaly detection in production plants \citep{maier2011anomaly}. A Prefix Tree Acceptor (PTA) represents paths with shared prefixes. States are merged when continuation frequencies are statistically compatible \citep{carrasco1999learning}. HyBUTLA recursively checks successors, considering deeper states first \citep{niggemann2012learning}. Comparative experiments assess convergence and scalability \citep{vodencarevic2013evaluating}. Neural methods also map measurements to discrete states whose anomaly detection utility requires separate evaluation \citep{overloper2024discretization}. ESM-LCD adapts state merging to answer tokens without concept labels. TRACE then tests whether the states retain concept information on new answers.

\paragraph{Statistical decisions and automatic labels.}
Finite samples can support an incorrect conclusion even when a measured score is high. Statistical verification therefore controls decision errors and can leave a test undecided \citep{younes2006error}. Automatic judges introduce a separate source of error. \citet{feng2026noisy} address imperfect LLM judges using human-labeled calibration data to correct their assessments and test a failure-rate threshold. TRACE uses no human-labeled calibration set. Its bounds consequently concern prediction performance against the specified automatic labels, not the correctness of those labels. Error control for sampling variation must not be interpreted as validation of the labeler.

\paragraph{Resulting gap.}
The reviewed work establishes ways to decode internal concepts, test output consistency, and reconstruct sequence models. It leaves three questions open for automata learned from free-form answers. \textbf{RQ1} asks whether concept presence can be recognized from one or a few reconstructed states on unseen answers, repeatedly across reconstructions of the same LLM. Neither internal localization nor successful sequence reconstruction establishes this external correspondence.

\textbf{RQ2} asks whether concept information is better captured by combinations of visited states and, separately, by their order. A consistency score for complete answers does not reveal either contribution. Comparing individual states, combined states, and changed state order on the same answers makes these distinct explanations testable.

\textbf{RQ3} asks when this evidence supports a reliable decision about a concept under test, rather than only a favorable prediction score. Neither output consistency nor accurate reproduction of a model's sequences establishes the reliability of the concept-level conclusions posed in RQ1 and RQ2. TRACE addresses this gap through predefined comparisons, controlled examples, and joint bounds on statistical decision errors, while distinguishing failed criteria from insufficient evidence. Its contribution is to make persistent concept information in answer structure testable under explicit decision criteria. The conclusions remain behavioral and conditional on the label definitions and sampling assumptions.

\section{Method}
\label{sec:method}

TRACE starts from known concepts. A generator LLM creates questions intended to elicit answers with or without them. These assignments stay attached to the fixed LLM's answers. An automaton groups answer prefixes with compatible continuations, without concept labels. Classifiers use selected states or short patterns, not complete traces as single features. TRACE tests reliable recognition across formulations and the contribution of combinations and order across separate reconstructions. Each LLM is assessed separately.

This section defines TRACE using reference labels indicating whether an answer expresses the concept. The experiments in Section~\ref{sec:protocol} instead use the concepts assigned to the questions as labels and apply the prespecified L1--L3 scale to mean scores over three automata. Additional checks and confidence intervals are reported there but do not determine these levels.

\subsection{Problem Definition and Automaton Reconstruction}
\label{sec:automaton_reconstruction}

\begin{figure}[!ht]
\centering
\resizebox{\linewidth}{!}{
\begin{tikzpicture}[x=1pt,y=-1pt,
  font=\fontsize{7.5}{9}\selectfont,
  heading/.style={anchor=west,inner sep=0pt,font=\fontsize{7.7}{9}\selectfont\bfseries},
  txt/.style={inner sep=0pt,align=center},
  state/.style={circle,draw=black!75,fill=white,minimum size=3.6pt,inner sep=0pt,line width=.45pt},
  shared/.style={state,draw=overviewgreen,fill=overviewgreen!40,line width=.7pt},
  edge/.style={-{Latex[length=1.8pt,width=1.5pt]},line width=.4pt,shorten <=2pt,shorten >=2.3pt},
  flow/.style={-{Latex[length=2.8pt,width=2.2pt]},line width=.7pt,draw=black!65}]
\definecolor{overviewgreen}{RGB}{37,103,83}
\path[use as bounding box] (0,0) rectangle (240,141);
\node[heading] at (0,6) {Given concept};
\node[heading] at (77,6) {1 Questions};
\node[heading] at (177,6) {2 Answers};
\node[anchor=west,inner sep=0pt] at (0,27) {cheese};
\node[anchor=west,inner sep=0pt,font=\fontsize{7.2}{9}\selectfont] at (77,21) {What is Gouda?};
\node[anchor=west,inner sep=0pt,font=\fontsize{7.2}{9}\selectfont] at (77,33) {What is feta?};
\draw[flow] (32,27)--(69,27);
\node[txt,font=\fontsize{6.8}{8}\selectfont] at (51,17) {LLM};
\draw[flow] (135,27)--(169,27);
\node[txt,font=\fontsize{6.8}{8}\selectfont] at (152,17) {LLM under test};
\node[anchor=west,inner sep=0pt,font=\fontsize{7.2}{9}\selectfont\ttfamily] at (177,21) {gouda is cheese};
\node[anchor=west,inner sep=0pt,font=\fontsize{7.2}{9}\selectfont\ttfamily] at (177,33) {feta is cheese};
\draw[flow] (209,39)--(209,45)--(2,45)--(2,85)--(9,85);

\node[heading] at (12,58) {3 Prefix tree};
\node[heading] at (81,58) {4 Merge states};
\node[heading] at (150,58) {5 Classifiers};
\node[state] (p0) at (12,85) {};
\node[state] (p1) at (25,75) {};
\node[shared] (p2) at (38,75) {};
\node[state] (p3) at (51,75) {};
\node[state] (p4) at (25,95) {};
\node[shared] (p5) at (38,95) {};
\node[state] (p6) at (51,95) {};
\draw[edge] (p0)--(p1);
\draw[edge] (p1)--(p2);
\draw[edge] (p2)--(p3);
\draw[edge] (p0)--(p4);
\draw[edge] (p4)--(p5);
\draw[edge] (p5)--(p6);
\node[txt] at (34,110) {7 states};
\draw[flow] (57,85)--(72,85);

\node[state] (q0) at (79,85) {};
\node[state] (q1) at (93,85) {};
\node[shared] (q2) at (107,85) {};
\node[state] (q3) at (121,85) {};
\draw[edge] (q0) to[bend left=36] (q1);
\draw[edge] (q0) to[bend right=36] (q1);
\draw[edge] (q1)--(q2);
\draw[edge] (q2)--(q3);
\node[txt] at (100,110) {4 states};
\draw[flow] (127,85)--(143,85);

\node[draw=black!55,line width=.45pt,minimum width=94pt,minimum height=40pt,
  inner sep=3pt,align=left,font=\fontsize{7.2}{8.5}\selectfont] at (193,86)
  {RQ1: few states\\RQ2: combinations\\and order (Sec.~\ref{sec:rq12})};
\draw[flow] (193,108)--(193,119);
\node[draw=black!55,line width=.45pt,minimum width=172pt,minimum height=20pt,
  inner sep=2pt,align=center] at (154,130)
  {RQ3: TRACE (Sec.~\ref{sec:rq3_test})\\Assess concept evidence (L1--L3)};
\end{tikzpicture}}
\caption{Illustrative workflow for RQ1--RQ3. Circles are automaton states. Shading illustrates a state merge. Classifiers predict concept presence from states and patterns (RQ1--RQ2). TRACE assesses the evidence (RQ3). Reference labels train classifiers, not the automaton.}
\label{fig:concept_overview}
\Description{A given concept, cheese, is supplied to a generator LLM, which produces questions such as What is Gouda? and What is feta? The fixed LLM M answers gouda is cheese and feta is cheese. These illustrative answers form a seven-state prefix tree. Merging compatible states gives a four-state automaton that preserves both answer paths. Shading marks two states merged into one. Its state traces supply RQ1 classifiers using few states and RQ2 classifiers testing combinations and order, explained in Section 3.2. RQ3 uses these classifiers and their comparisons in TRACE to assess concept evidence at levels L1 to L3, explained in Section 3.3.}
\end{figure}
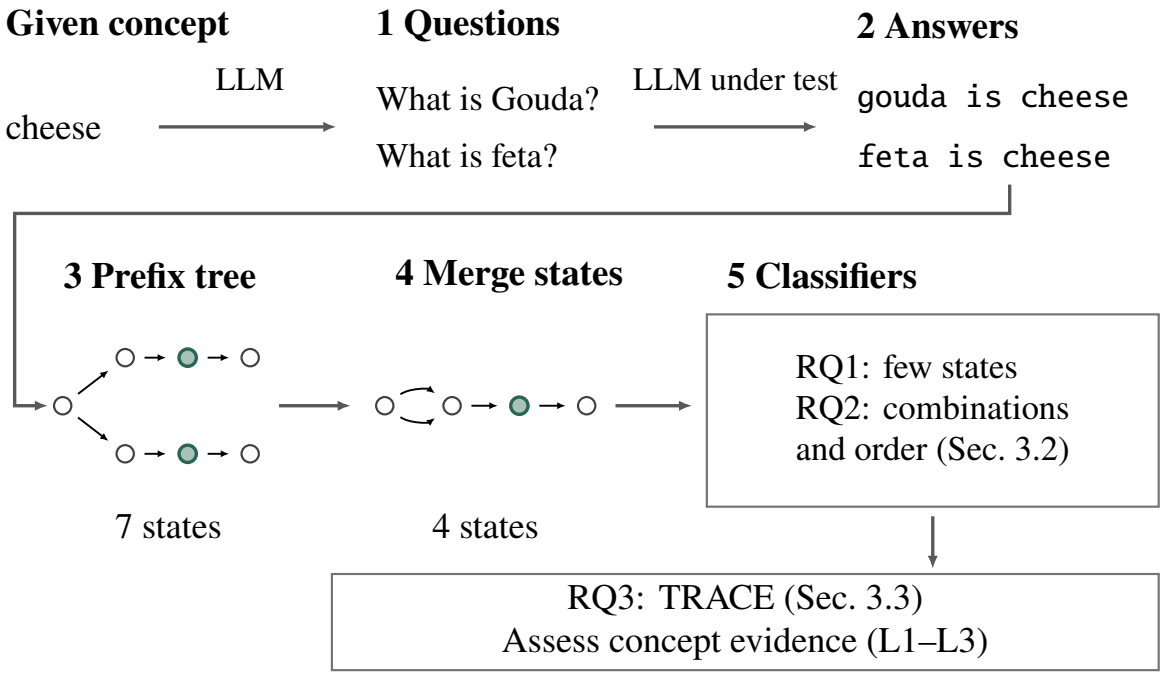

Figure~\ref{fig:concept_overview} follows given concepts through LLM-generated questions and answers to automaton-based concept tests.

\noindent\textbf{Step 1: Questions.}\quad Given a finite concept set \(C\), a generator LLM creates varied questions intended to elicit answers with or without each concept. This allows testing across formulations.

\noindent\textbf{Step 2: Answers.}\quad The fixed LLM \(M\) under test generates answer \(a_i\) to each question \(q_i\). The intended concept label stays attached to its answer.

\noindent\textbf{Step 3: Prefix tree.}\quad A Prefix Tree Acceptor (PTA) stores answers as paths in token order. Starting with one initial state, it adds a state for each new prefix, an answer's initial token sequence. Shared prefixes reuse states, so the count is at most the total token count plus one. Each answer is
\[
a_i=(\omega_1,\ldots,\omega_n)\in\Omega^\ast,
\]
where \(\omega_k\) is token \(k\), \(n\) is the answer length, and \(\Omega\) is the analysis-token alphabet. The set \(\Omega^\ast\) contains all finite token sequences.

\noindent\textbf{Step 4: Merge states.}\quad ESM-LCD merges states with compatible next-token and answer-ending frequencies, preserving answer paths. For example, one European-food reconstruction reduces about 435,000 states to 8,600 (98\% fewer). This abstraction lets different answer prefixes share states. We seek recurring states across differently worded answers expressing the same concept. The resulting deterministic automaton is
\[
\widehat A=(\widehat S,\widehat s_0,\Omega,\widehat\delta,\widehat F),
\qquad
\widehat\delta:\widehat S\times\Omega\rightharpoonup\widehat S.
\]
The hat denotes reconstruction from answers. Here, \(\widehat S\) is the state set, \(\widehat s_0\) the initial state, and \(\widehat F\) the states where an answer may end. The transition function \(\widehat\delta\) maps a state and token to a successor. The arrow \(\rightharpoonup\) allows missing transitions.

\noindent\textbf{Step 5: Classifiers.}\quad An automaton alone does not identify concepts. Reading answer \(a_i\) gives trace \(\pi_i\), a finite state sequence in \(\widehat S^\ast\), with missing transitions recorded. For concept \(c\in C\), a \emph{binary classifier} \(R_c\) uses selected state or pattern features from this trace to predict concept presence.

To label answers consistently, we specify each concept's intended meaning and excluded uses before assessment. For \emph{Gouda} as cheese, a reference to the city does not count. Descriptions without the concept name can count. The reference label \(b_c(a_i)\in\{1,0,\texttt{?}\}\) describes the complete answer: concept present, absent, or unresolved. An unresolved label is not treated as absence.

These labels train and assess the classifier, not the automaton. Its output \(R_c(\pi_i)\) is 1 for presence and 0 for absence, assessed against \(b_c(a_i)\).

The reconstructed automaton is the common input for RQ1--RQ3. RQ1 tests recognition from few predefined states. RQ2 tests the benefit of combinations and, separately, order (Section~\ref{sec:rq12}). RQ3 evaluates these classifiers and their comparisons to grade concept evidence (Section~\ref{sec:rq3_test}). A failed test does not establish absence of learning. The outcomes do not establish concept acquisition or internal storage.

\subsection{RQ1 and RQ2: States and Paths}
\label{sec:rq12}

For RQ1 and RQ2, the classifiers in Figure~\ref{fig:concept_overview} use selected features from complete traces through the reconstructed automaton. A \emph{feature} records a visit to a selected state of the reconstructed automaton or the occurrence of a short pattern of its states. Reliable prediction would show that these selected features carry concept information. It would not show that the whole sequence is necessary. All classifiers are assessed on identical test answers and reference labels. Matthews correlation coefficient (MCC) measures agreement between predicted and reference classes, accounting for correct and incorrect predictions in both classes.

For RQ1, a \emph{state classifier} predicts from one or a few selected state features. Validation answers select them. Test answers assess quality and whether classifiers from separate automata recognize the concept in the same answers. This tests recognition from few automaton states, not the LLM's internal layers.

For RQ2, a \emph{path classifier} combines features for selected state patterns. Different full traces can contain the same short patterns. The question is whether combinations and order improve recognition. A path classifier can succeed when a few individual states do not, so TRACE does not require RQ1's localization criterion to pass.

We compare several variants. The simplest records shared states without considering their order. A second requires the same consecutive states, from a state pair to a short subpath. A third allows specified numbers of intervening states but preserves the order of the selected states. Writing \(s_k\) for state \(k\), traces \((s_1,s_2,s_3)\) and \((s_1,s_4,s_3)\) share pattern \((s_1,s_3)\) when one intervening state is skipped. Both ordered variants stay within a segment of existing transitions. A separate variant records two subpaths around an explicitly marked \emph{mapping gap}, a missing transition for an answer token. It does not join them into a continuous path.

Feature extraction searches the full trace, but prediction uses only selected features. Validation selects the pattern variant and feature count before testing. To test order, we separately fit a classifier after shuffling states within each gap-free segment. Shuffling preserves state counts, gap boundaries, and trace length. Its output is a control sequence, not an automaton path.

Let \(R_{\mathrm I}^\ast\) and \(R_{\mathrm P}^\ast\) be the individual-state (I) and path (P) classifiers. The superscript \(\ast\) denotes selection using validation answers. Let \(R_{\mathrm{shuffle}}\) be the classifier fitted to shuffled traces. For any classifier \(R\), let \(Q(R)\) be its MCC on the same held-out answers. We measure the path classifier's gains over the individual-state and shuffled-trace classifiers:
\begin{align}
\Delta_{\mathrm{dist}}&=Q(R_{\mathrm P}^\ast)-Q(R_{\mathrm I}^\ast),\\
\Delta_{\mathrm{order}}&=Q(R_{\mathrm P}^\ast)
-Q(R_{\mathrm{shuffle}}).
\label{eq:confirmatory_effects}
\end{align}
The difference \(\Delta_{\mathrm{dist}}\) measures the gain from combining states over an individual state. The difference \(\Delta_{\mathrm{order}}\) measures the gain from retaining order over the refitted shuffled-trace classifier. Either can be positive, zero, or negative. Combining states can help without order helping. These comparisons assess limited feature sets. They do not establish equivalence to an unrestricted whole-path classifier, which this study does not fit.

\subsection{RQ3: The TRACE Test for Concept Evidence}
\label{sec:rq3_test}

For RQ3 in Figure~\ref{fig:concept_overview}, TRACE selects a state or path classifier as each automaton's \emph{recognition classifier} (Section~\ref{sec:rq12}). L1--L3 are nested evidence levels for a concept, not classifier types or individual predictions. L1 recognition and L2 combination gains remain positive findings without an L3 gain over text features. Levels do not rank the LLM's knowledge. Here, step numbers refer to Algorithm~\ref{alg:binary_learning}. Stages A--D match Figure~\ref{fig:trace_example}.

\begin{figure*}[!t]
\centering
\begin{tikzpicture}[x=1pt,y=-.82pt,
  font=\fontsize{8}{9.4}\selectfont,
  txt/.style={anchor=west,inner sep=0pt,align=left},
  val/.style={inner sep=0pt,align=center},
  head/.style={anchor=west,inner sep=0pt,font=\fontsize{8.3}{10}\selectfont\bfseries}]
\definecolor{traceblue}{RGB}{40,83,117}
\definecolor{tracegreen}{RGB}{37,103,83}
\definecolor{traceerror}{RGB}{151,49,55}
\path[use as bounding box] (0,0) rectangle (396,475);
\node[head] at (0,6) {TARGET CONCEPT: CHEESE};
\node[anchor=east,inner sep=0pt,text=black!65] at (396,6) {Hypothetical example, not results};
\fill[traceblue!7] (0,18) rectangle (192,32);
\fill[traceblue!7] (204,18) rectangle (396,32);
\node[head,text=traceblue] at (4,25) {A\quad Data preprocessing (\ref{alg:trace:fix}--\ref{alg:trace:labels})};
\node[head,text=traceblue] at (208,25) {B\quad Automaton and classifier learning (\ref{alg:trace:reconstruct}--\ref{alg:trace:train})};
\draw[black!15,line width=.4pt] (198,18)--(198,122);
\node[txt] at (4,43) {Concept: cheese as food, including negation};
\node[txt] at (4,55) {Test questions $q_j\rightarrow$ LLM $M\rightarrow$ answers $a_j$};
\node[txt] at (4,67) {$q_1$: Is cheese used in fondue?};
\node[txt] at (4,79) {$q_2$: What does Cuxhaven have?};
\node[txt] at (4,91) {$q_3$: What is Cheddar made from?};
\node[txt] at (4,103) {$q_4$: When does the ferry leave?};
\node[txt] at (4,115) {Labels: $a_1,a_3,c_1\rightarrow 1$, $a_2,a_4,c_2\rightarrow 0$};
\node[txt] at (208,43) {Answer sample 1 includes: Gouda is a cheese.};
\node[txt] at (208,55) {Answer $\rightarrow$ tokens: gouda $\mid$ is $\mid$ a $\mid$ cheese $\mid$ .};
\node[txt] at (208,67) {Prefix tree $\rightarrow$ merge states $\rightarrow$ automaton $A_1$};
\node[txt] at (208,79) {Answer samples 2, 3 $\rightarrow$ $A_2,A_3$ (no concept labels)};
\node[txt] at (208,91) {Gouda answer $\rightarrow A_1\rightarrow(s_0,s_4,s_9,s_{12},s_{18},s_{22})$};
\node[txt] at (208,103) {States + labels $\rightarrow$ state classifier (RQ1)};
\node[txt] at (208,115) {Trace patterns + labels $\rightarrow$ path classifier (RQ2)};
\begin{scope}[shift={(0,-14)}]
\fill[tracegreen!7] (0,143) rectangle (396,157);
\node[head,text=tracegreen] at (4,150) {C\quad Parameter calibration (\ref{alg:trace:calibrate}--\ref{alg:trace:save})};
\node[txt] at (4,171) {Validation answer: Brie is a cheese.\qquad Reference label 1, path classifier $P_1$ score .8};
\node[txt] at (4,186) {Threshold .5 $\rightarrow$ prediction 1 (match)};
\node[txt] at (215,186) {Threshold .9 $\rightarrow$ prediction 0 (error)};
\node[txt] at (4,201) {All validation answers select size, recognition classifier, features, and thresholds $\rightarrow$ save};
\fill[traceblue!7] (0,214) rectangle (396,228);
\node[head,text=traceblue] at (4,221) {D\quad Testing and decision (\ref{alg:trace:predict}--\ref{alg:trace:report})};
\node[txt] at (4,241) {$a_1\rightarrow A_1\rightarrow$ full path $(s_0,s_7,s_{12},s_{18},s_{22})\rightarrow$ selected patterns $\rightarrow P_1\rightarrow 1$};
\fill[black!4] (0,250) rectangle (396,295);
\node[txt,font=\fontsize{8}{9}\selectfont\bfseries] at (4,271) {Test answers to questions in panel A\\Control texts from templates};
\node[val,font=\fontsize{7.3}{8.5}\selectfont\bfseries] at (176,271) {Reference\\label};
\node[val,font=\fontsize{8}{9}\selectfont\bfseries] at (239,259) {Path classifiers\\(complete-path input)};
\node[val,font=\fontsize{8}{9}\selectfont\bfseries] at (342,259) {Comparisons with $P_1$\\(influence of state sequences)};
\foreach \x/\id in {210/1,239/2,268/3}{
  \node[val,font=\fontsize{8}{9}\selectfont] at (\x,280) {$P_{\id}$};
  \node[val,font=\fontsize{7}{9}\selectfont] at (\x,291) {from $A_{\id}$};
}
\node[val,font=\fontsize{7.3}{8}\selectfont] at (306,285) {Individual\\state};
\node[val,font=\fontsize{7.3}{8}\selectfont] at (342,285) {Shuffled\\trace};
\node[val,font=\fontsize{7.3}{8}\selectfont] at (379,285) {Direct\\text};
\foreach \id/\sentence/\y in {
  {$q_1\rightarrow a_1$}/{Fondue contains cheese.}/301,
  {$q_2\rightarrow a_2$}/{Cuxhaven has a harbor.}/315,
  {$q_3\rightarrow a_3$}/{Cheddar is made from milk.}/329,
  {$q_4\rightarrow a_4$}/{The ferry leaves at noon.}/343}{
  \node[txt] at (4,\y) {\id};
  \node[txt] at (40,\y) {\sentence};
  \draw[black!12,line width=.35pt] (0,\y+7)--(396,\y+7);
}
\foreach \y/\reference/\comparison in {301/1/1,315/0/1,329/1/0,343/0/0}{
  \node[val,font=\fontsize{8}{9.4}\selectfont\bfseries] at (176,\y) {\reference};
  \foreach \x in {210,239,268,379}
    \node[val] at (\x,\y) {\reference};
  \foreach \x in {306,342}
    \node[val] at (\x,\y) {\comparison};
}
\foreach \y in {315,329}
  \foreach \x in {306,342}
    \draw[traceerror,line width=.6pt] (\x-5,\y-5.4) rectangle (\x+5,\y+5.4);
\fill[tracegreen!5] (0,350) rectangle (396,378);
\node[txt] at (4,357) {$c_1$};
\node[txt] at (40,357) {This dish contains no cheese.};
\node[txt] at (4,371) {$c_2$};
\node[txt] at (40,371) {This ship carries no cars.};
\node[val,font=\fontsize{8}{9.4}\selectfont\bfseries] at (176,357) {1};
\foreach \x in {210,268}
  \node[val] at (\x,357) {1};
\node[val] at (239,357) {1};
\node[val,font=\fontsize{8}{9.4}\selectfont\bfseries] at (176,371) {0};
\foreach \x in {210,239,268}
  \node[val] at (\x,371) {0};
\draw[black!45,line width=.5pt] (0,378)--(396,378);
\fill[traceblue!5] (0,384) rectangle (396,412);
\fill[tracegreen!5] (0,412) rectangle (396,426);
\node[txt] at (4,391) {\textbf{L1 quality:} MCC on four test answers};
\foreach \x/\mcc in {210/1,239/1,268/1,306/0,342/0,379/1}
  \node[val] at (\x,391) {\mcc};
\node[txt] at (4,405) {\textbf{L1 agreement:} answers predicted positive};
\foreach \x in {210,239,268}
  \node[val] at (\x,405) {$a_1,a_3$};
\node[txt] at (4,419) {\textbf{L1 control texts:} correct on $c_1,c_2$};
\foreach \x in {210,239,268}
  \node[val] at (\x,419) {2/2};
\foreach \x in {194,286}
  \draw[black!22,line width=.4pt] (\x,250)--(\x,426);
\draw[black!45,line width=.5pt] (0,426)--(396,426);
\node[txt] at (4,438) {\textbf{L2:} Combining states and retaining order: $P_1$ beats individual state and shuffled trace (MCC $1>0$).};
\node[txt] at (4,451) {\textbf{L3:} Added value beyond text: $P_1$ ties direct text (MCC $1=1$). No gain in these rows.};
\fill[tracegreen!7] (0,460) rectangle (396,488);
\node[txt] at (4,468) {Full hypothetical test: L1 supported, L2 supported, L3 unresolved};
\node[head,text=tracegreen,font=\fontsize{8}{9.4}\selectfont\bfseries] at (4,481) {Concept evidence for cheese: decision $T=1$, evidence level $L=2$ (step \ref{alg:trace:report})};
\end{scope}
\end{tikzpicture}
\caption{Hypothetical test for \emph{cheese as food}. LLM $M$ answers question $q_j$ with text $a_j$. Texts $c_1,c_2$ are template controls. In automaton $A_i$, $s_k$ denotes state $k$ and $s_0$ the initial state. Its path classifier $P_i$ uses selected patterns from full traces. Comparisons are fitted separately. Predictions 1 and 0 mean concept presence and absence. Boxes mark errors. MCC measures agreement with reference labels. Full-test support for L1 and L2 is assumed, not established by these rows. Evidence concerns behavior, not internal storage.}
\label{fig:trace_example}
\Description{Four stages of a hypothetical cheese-concept test: question and answer generation, automaton and classifier learning, validation-based selection, and held-out prediction comparisons. The table distinguishes reference labels, three path classifiers, and individual-state, shuffled-trace, and direct-text comparisons. L1 and L2 support is assumed for illustration, not an empirical result.}
\end{figure*}

\noindent\textbf{A. Data preprocessing.}\quad Steps~\ref{alg:trace:fix}--\ref{alg:trace:labels} prepare questions, answers, and reference labels (Figure~\ref{fig:trace_example}A). Known concepts determine the intended answer classes before question generation. Related formulations form one \emph{question group}, kept wholly in reconstruction, validation, or testing to prevent overlap. Labels for classifier fitting and assessment follow the fixed labeling procedure.

Figure~\ref{fig:trace_example}A shows four test questions $q_1,\ldots,q_4$. Panel D lists their answers $a_1,\ldots,a_4$ from $M$. For example, $q_4$ asks when the ferry leaves, and $a_4$ is \emph{The ferry leaves at noon.} Template controls $c_1,c_2$ are fixed texts, not answers from $M$. They test negation: \emph{no cheese} in $c_1$ mentions cheese, whereas \emph{no cars} in $c_2$ does not. This checks concept content rather than negation alone.

\begin{samepage}
\noindent\textbf{B. Automaton and classifier learning.}\quad Steps~\ref{alg:trace:reconstruct}--\ref{alg:trace:train} use separate \emph{reconstruction-answer} samples from $M$ for automaton and classifier learning (Figure~\ref{fig:trace_example}B). Step~\ref{alg:trace:reconstruct} splits \emph{Gouda is a cheese.} into lowercase words and punctuation, the \emph{analysis tokens}. ESM-LCD builds a prefix tree and merges compatible states (Section~\ref{sec:automaton_reconstruction}), giving automaton $A_i$ from sample $i$ without concept labels.

\end{samepage}

ESM-LCD tries similar candidate states first. Its weighted distance compares next-token and short-continuation distributions by Jensen--Shannon divergence (weights .60, .25) and outgoing-token sets by Jaccard distance (.15). For state visit counts \(n_1,n_2\), the Hoeffding check~\citep{carrasco1999learning} permits each next-token or ending-frequency difference up to \(\sqrt{\ln(2/.18)/2}(n_1^{-1/2}+n_2^{-1/2})\), where \(\ln\) is the natural logarithm. Required successor merges must also pass before any change, preserving one successor per token.

To recognize concepts, step~\ref{alg:trace:train} trains the classifiers from Section~\ref{sec:rq12} on features from full training-answer traces in $A_i$. The Gouda trace supplies state $s_{18}$ to RQ1's \emph{state classifier} and subpath $(s_{12},s_{18})$ to RQ2's \emph{path classifier}, with reference label 1. Feature weights compare presence-to-absence ratios in positive and negative training answers: take the natural logarithm after dividing the first ratio by the second. Adding one to each count avoids zeros. Prediction sums selected weights. Comparisons use the same labeled answers. \emph{Direct-text classifiers} use question or answer features without an automaton. The LLM $M$ remains unchanged.

\noindent\textbf{C. Parameter calibration.}\quad Steps~\ref{alg:trace:calibrate}--\ref{alg:trace:save} select and save automaton size, classifiers, feature counts, and thresholds using validation answers (Figure~\ref{fig:trace_example}C). Path classifier $P_1$ scores .8 for reference label 1. Threshold .5 predicts 1, whereas .9 predicts 0. Test answers and controls remain reserved for later assessment. Step~\ref{alg:trace:fix} fixes acceptance requirements to prevent choosing criteria after seeing test results.

\noindent\textbf{D. Testing and decision.}\quad Steps~\ref{alg:trace:predict}--\ref{alg:trace:report} apply the saved models unchanged (Figure~\ref{fig:trace_example}D). A missing transition resumes at the token's most frequent target state across the automaton. An unseen token leaves the current state unchanged. Both mark mapping gaps, never edges of a continuous path.

Step~\ref{alg:trace:predict} supplies the predictions in Figure~\ref{fig:trace_example}D. MCC compares them with reference labels. A \emph{positive-answer set} contains answers predicted to express the concept. All three sets equal $\{a_1,a_3\}$, showing recognition of the same answers across separate automata. Each control-text type is assessed separately.

\begin{samepage}
\noindent\textbf{L1: reliable recognition.}\quad L1 supports reliable concept recognition in new answers across separately learned automata. Step~\ref{alg:trace:l1} requires every recognition classifier to pass the quality and control-text checks (Figure~\ref{fig:trace_example}D, L1 rows). \emph{Agreement} requires every classifier pair to recognize the concept in sufficiently overlapping answer sets, not to match states. L1 does not require a gain over another classifier or establish RQ1's few-state result. Table~\ref{tab:main_requirements} gives the thresholds.

\end{samepage}

\begin{samepage}
\noindent\textbf{L2: gains from state combinations and order.}\quad L2 retains L1 and tests whether combining states improves prediction. Here $P_i$ denotes the selected path classifier $R_{\mathrm P}^\ast$ for automaton $A_i$ ($P_1$ in Figure~\ref{fig:trace_example}D, L2 row). Step~\ref{alg:trace:l2} requires each $P_i$ to gain MCC over an individual-state classifier and, for ordered patterns, a separately fitted shuffled-trace classifier. $P_i$ uses selected patterns, not every detail of the path. No classifier using the entire sequence without this feature restriction is fitted. Thus, L2 does not answer whether small parts outperform whole paths.

\end{samepage}

\noindent\textbf{L3: gains over text features.}\quad L3 asks whether automaton features improve prediction beyond features obtained directly from text. The predefined text classifiers use, for example, short word sequences or answer length, without an automaton. For each $P_i$, the text classifier with the highest validation MCC is selected before testing. Step~\ref{alg:trace:l3} retains L2 and requires each $P_i$ to beat that classifier's test MCC. This is not a comparison with unrestricted whole-text or whole-path models. Neither classifier type is assumed stronger. Figure~\ref{fig:trace_example}D (L3) shows no gain: $P_1$ and direct text both score MCC 1.

The general TRACE test uses the fixed requirements in Table~\ref{tab:main_requirements}. Sensitivity is the fraction of positive answers recognized. Paired area under the receiver operating characteristic curve (AUC) measures how often a positive answer scores above its predefined negative partner, with half credit for ties. Unresolved or incorrectly paired labels leave it unavailable. Jaccard agreement is computed within observation groups formed by source-question links or identical answer text. It divides the number predicted positive by both classifiers by the number predicted positive by either. An empty union receives one. Group values are averaged equally so larger groups do not dominate.

\begin{table}[t]
\caption{Fixed TRACE requirements. Population criteria require joint lower confidence bounds. Validation and fixed-text checks are separate. Every required classifier or pair must pass.}
\label{tab:main_requirements}
\centering
\small
\begin{tabular}{p{.68\linewidth}r}
\toprule
Requirement & Threshold\\
\midrule
Mean / minimum validation MCC across reconstructions & .35 / .20\\
L1 test MCC / sensitivity / paired AUC & .20 / .65 / .55\\
L1 positive-prediction Jaccard across reconstructions & .60\\
L1 accuracy in each fixed-control group & .90\\
L2 MCC gain over the individual-state classifier & .05\\
L2 additional gain over shuffled traces for ordered classifiers & .03\\
L3 MCC gain over the selected direct-text classifier & .02\\
Minimum independent reconstructions per fixed LLM & 3\\
Total test-data error budget / positive-class weight & .05 / .50\\
\bottomrule
\end{tabular}
\end{table}

Fixed controls require nine correct predictions among ten texts in each group: direct, paraphrased, negated, and quoted mentions, unrelated and related absence, negation of another concept, and references without target content. This prevents averages from hiding failures on specific text types.

Finite samples can give misleading scores. Step~\ref{alg:trace:bounds} therefore uses \emph{joint confidence bounds}, lower and upper limits accounting for all required population tests. A lower bound reaching a threshold supports the criterion. An upper bound below it establishes failure. Otherwise, the result is inconclusive. Under Theorem~\ref{thm:rq3_error}'s assumptions, \(\eta\in(0,1)\) bounds the probability of any incorrect conclusive result. This excludes automatic-label errors and population guarantees for fixed controls. Step~\ref{alg:trace:fix} checks whether the planned data could support L1 even with perfect predictions. If not, assessment is unavailable.

Step~\ref{alg:trace:report} returns \(T(M,c)=1\) if L1 passes, 0 if it fails, and \texttt{?} if undecided. \(L(M,c)\) gives the highest supported level, 0 for none, or \texttt{?} for undecided L1. Figure~\ref{fig:trace_example}D's final rows assume L1 and L2 pass step~\ref{alg:trace:bounds}. L3 remains unresolved, preserving L2. Cheese therefore receives $T=1$ and $L=2$: behavioral evidence of learning. Missing data and statistical uncertainty are reported separately.

\begin{algorithm*}[!t]
\caption{TRACE workflow, with the stages of Figure~\ref{fig:trace_example}}
\label{alg:binary_learning}
\small
\begin{algorithmic}[1]
\Require Fixed LLM \(M\), concept set \(C\) with definitions, question generator, and fixed reference-labeling procedure
\Ensure For each \(c\in C\), concept decision \(T(M,c)\), evidence level \(L(M,c)\), and reasons
\Statex \textbf{A. Data preprocessing}
\State Fix model settings, acceptance requirements, and error probability bound \(\eta\) (Table~\ref{tab:main_requirements}). Check whether the planned data could support L1. Reserve separate question groups for reconstruction, validation, and testing\label{alg:trace:fix}
\State Generate questions intended to elicit each concept or its absence. Collect \(M\)'s answers within the assigned groups\label{alg:trace:questions}
\State Add template control texts. Assign reference labels to answers and controls using the fixed labeling procedure\label{alg:trace:labels}
\Statex \textbf{B. Automaton and classifier learning}
\State For each reconstruction answer sample \(i\), build a prefix tree of analysis tokens and merge compatible states into candidate automata \(A_i\), without concept labels\label{alg:trace:reconstruct}
\State Extract state and pattern features from each full answer trace in \(A_i\). Train each concept's state, path, and comparison classifiers on the same labeled answers\label{alg:trace:train}
\Statex \textbf{C. Parameter calibration}
\State Use validation answers to select automaton size, recognition, path, and comparison classifiers, feature counts, and prediction thresholds\label{alg:trace:calibrate}
\State Save automata, classifiers, mapping rules, labeling procedure, and settings. Leave them unchanged\label{alg:trace:save}
\Statex \textbf{D. Testing and decision, for each \(c\in C\)}
\State Extract selected features from full test-answer traces in every automaton and apply saved classifiers. Use identical test answers for comparisons. Also apply recognition classifiers to controls\label{alg:trace:predict}
\State L1: assess prediction quality against reference labels and accuracy in every control group for each recognition classifier. Compare positive-answer sets for every reconstruction pair\label{alg:trace:quality}\label{alg:trace:agreement}\label{alg:trace:controls}\label{alg:trace:l1}
\State L2: measure each path classifier's MCC gains over individual-state and, if ordered, shuffled-trace classifiers. L3: measure its gain over the selected direct-text classifier\label{alg:trace:comparisons}\label{alg:trace:l2}\label{alg:trace:l3}
\State Require all checks for each level to pass, using joint confidence bounds with \(\eta\) for quality, agreement, and gains and observed accuracy for fixed controls. L2 requires L1, and L3 requires L2\label{alg:trace:bounds}
\State \Return \(T(M,c)\), \(L(M,c)\), and reasons. Missing or invalid data leave affected assessments unresolved\label{alg:trace:report}
\end{algorithmic}
\end{algorithm*}

\noindent\textit{Implementation note: additional content checks.}\quad A separate LLM can check question form and actual answer content: a cheese question may receive \emph{I do not know.} To avoid copying expectations, it uses concept definitions but not question intentions or TRACE predictions. These checks can be wrong and, in Section~\ref{sec:protocol}, are diagnostic only.

OpenAI's ChatGPT and Codex assisted code implementation, debugging, and review. Automated tests checked for implementation errors.

\Needspace{8\baselineskip}
\section{Evaluation}
\label{sec:evaluation}

\subsection{Experimental Design}
\label{sec:protocol}
\label{sec:experimental_design}

We test whether recurring states and state patterns in LLM answers identify known concepts across different formulations. RQ1 tests recognition from few states. RQ2 tests the added value of combinations and order. RQ3 tests practical black-box assessment. All classifiers for one model--concept case use the same fitting, validation, and test answers. Their comparisons therefore measure contributions of different features rather than differences in test data.

\paragraph{Data and prediction task.}
We generate questions intended to elicit answers with or without each of 100 known European food concepts. Each answer inherits the intended concept label of its question. These \emph{construction labels} train and assess the classifiers. Llama~3.2~3B Instruct and Llama~3.1~8B Instruct, abbreviated 3B and 8B, supply 200 model--concept cases. The V15.3 collection contains 208,000 questions and 1,248,000 answers. Additional answer checks by a separate LLM are diagnostic only: they neither replace these labels nor exclude answers.

Each case has 600 fitting, 600 validation, and 5,040 test answers from 20, 20, and 168 question groups. Entire groups stay together so related questions cannot cross these subsets. Test labels contain 3,024 positives and 2,016 negatives. All three existing label-free automata per LLM were fixed before scoring and are retained. Their sizes range from 7,022 to 8,639 states, above the requested 1,000.

\paragraph{RQ1: Recognition from few states.}
We fit classifiers using one state or up to four states visited by an answer. Their test scores measure whether small parts of the automaton carry concept information. A constant classifier predicts the fitting-set majority as a reference. Only answers, not questions or metadata, supply prediction features.

\paragraph{RQ2: Contributions of combination and order.}
State sets are compared with individual states to measure the benefit of combination. For order, classifiers using up to four patterns of two to five consecutive states are compared with separately fitted classifiers on shuffled traces. Patterns stay within valid trace segments. Shuffling preserves state counts, segment lengths, and gap boundaries, so this comparison tests order rather than those properties. Four patterns can involve more than four states.

\paragraph{Fitting and measurement.}
Classifiers sum feature weights fitted from positive and negative answer occurrences, with smoothing for zero counts. Validation selects one, two, or four features and a threshold, preferring the smallest rule within .02 MCC of the best. Individual-state classifiers use one feature. MCC is computed from test confusion counts at the observed 60/40 class proportions. It equals 1 for perfect agreement, 0 for no correlation, and is undefined for constant predictions. Balanced accuracy averages the correct-positive and correct-negative rates. Reported means average the three reconstructions per case, then all 100 concepts per LLM.

Paired intervals contain the middle 95\% of values from 1,000 bootstrap resamples of complete groups linked by question origin or shared generation records. Identical draws for all methods keep the comparisons paired, while grouped sampling preserves dependence within those groups. The intervals describe each case and comparison, not the mean across concepts.

\paragraph{RQ3: Graded concept evidence.}
We summarize recognition and additional contributions using a prespecified L1--L3 scale. Methods are selected by mean validation MCC over the three automata. Recognition selects among individual-state, state-set, and path classifiers. Combination selects between state sets and paths. The text comparison selects between a classifier using answer tokens and adjacent token pairs (bigrams) and one using answer length in 16-token bins, with a final bin starting at 192. Ties follow the listed order.

The selected methods' unrounded mean test MCC determines the assignment. L1 requires recognition MCC at least .20. L2 additionally requires a gain of at least .05 for the combination over one state and, if ordered patterns are selected, at least .03 over shuffling. L3 additionally requires the same combination to exceed the selected text classifier by at least .02. These stages distinguish recognition, combination, and information beyond text features. Additional checks and uncertainty intervals are diagnostic for this exploratory scale.

\subsection{Empirical Results}
\label{sec:empirical_results}

The results provide positive evidence for concept recognition, state combinations, and graded black-box assessment (RQ1--RQ3).

\paragraph{RQ1: Positive recognition evidence.}
Individual states reach mean MCC .428 for 3B and .380 for 8B. State sets reach .526 and .465, with balanced accuracy .728 and .694 (Table~\ref{tab:empirical_performance}). Thus, few selected states retain useful information about the intended concepts.

\begin{table}[H]
\caption{Test performance against construction labels, averaged over three fixed reconstructions and then 100 concepts per LLM. BA denotes balanced accuracy. Each nonconstant method has 100 defined MCCs. Constant-prediction MCC is undefined (n/a), not zero.}
\label{tab:empirical_performance}
\centering
\small
\begin{tabular}{@{}p{.46\linewidth}rrrr@{}}
\toprule
 & \multicolumn{2}{c}{MCC} & \multicolumn{2}{c}{BA}\\
Classifier features & 3B & 8B & 3B & 8B\\
\midrule
Individual state & .428 & .380 & .671 & .645\\
State set (up to four) & .526 & .465 & .728 & .694\\
Short path patterns & .339 & .339 & .614 & .615\\
Shuffled trace & .221 & .212 & .559 & .554\\
Answer tokens / bigrams & .736 & .698 & .859 & .836\\
Answer length & .136 & .110 & .552 & .536\\
Constant prediction & n/a & n/a & .500 & .500\\
\bottomrule
\end{tabular}
\end{table}

\paragraph{RQ2: Positive combination and order effects.}
State sets improve mean MCC over individual states by .098 and .085. Their pointwise intervals are positive in 86 and 91 of 100 concepts. Separately, path patterns improve over their shuffled comparisons by .118 and .127, with positive intervals in 89 and 96 cases (Table~\ref{tab:empirical_differences}). Both comparisons therefore support benefits of answer structure across many concepts.

\begin{table}[H]
\caption{Paired MCC differences, first method minus second. Means cover 100 concepts per LLM. Counts give cases with a pointwise 95\% interval entirely above zero and all 1,000 resamples defined. These counts do not provide joint error control or count passed TRACE tests.}
\label{tab:empirical_differences}
\centering
\small
\begin{tabular}{@{}p{.36\linewidth}rrrr@{}}
\toprule
 & \multicolumn{2}{c}{Mean difference} & \multicolumn{2}{c}{Positive intervals}\\
Comparison & 3B & 8B & 3B & 8B\\
\midrule
State set $-$ individual state & .098 & .085 & 86/100 & 91/100\\
Path $-$ individual state & $-.089$ & $-.041$ & 17/100 & 29/100\\
Path $-$ shuffled trace & .118 & .127 & 89/100 & 96/100\\
Path $-$ answer tokens & $-.397$ & $-.359$ & 1/100 & 0/100\\
Path $-$ answer length & .204 & .229 & 89/100 & 97/100\\
\bottomrule
\end{tabular}
\end{table}

\paragraph{RQ3: Graded evidence.}
All cases receive an exploratory level (Table~\ref{tab:exploratory_levels}). The highest levels are 59 L1, 140 L2, and one L3. The L3 case is blanching at 3B. These assignments preserve positive recognition and combination evidence even when the stronger text-comparison criterion is not met.

\begin{table}[H]
\caption{Exploratory evidence levels by LLM. Highest-level columns are disjoint. At-least columns are cumulative: L3 also includes L2 and L1. No model--concept case is excluded.}
\label{tab:exploratory_levels}
\centering
\small
\begin{tabular}{@{}lrrrrr@{}}
\toprule
 & \multicolumn{3}{c}{Highest level} & \multicolumn{2}{c}{At least}\\
LLM & L1 & L2 & L3 & L1 & L2\\
\midrule
3B & 27 & 72 & 1 & 100 & 73\\
8B & 32 & 68 & 0 & 100 & 68\\
Total & 59 & 140 & 1 & 200 & 141\\
\bottomrule
\end{tabular}
\end{table}

\subsection{Discussion}
\label{sec:results}

The results support using recurring answer patterns to investigate concept learning. As in CheckList \citep{ribeiro2020checklist}, the comparisons test specific properties beyond aggregate accuracy.

\paragraph{RQ1: Information in few states.}
The results provide positive evidence that few automaton states carry concept information without access to internal LLM states.

\paragraph{RQ2: Contributions of combination and order.}
The results provide positive evidence for combination gains and a separate order benefit. State sets are selected in 193 cases and paths in seven, so L2 primarily reflects joint state information. Path patterns outperform shuffling but remain below individual states on average.

For cheese (F001), the 3B state set reaches L2: MCC .554 versus .468 for one state, a gain of .086 with pointwise interval [.079, .093]. The separate order gain is .112 [.090, .134]. Answer-token MCC is .839: combination helps without beating text features.

\paragraph{RQ3: Practical black-box assessment.}
The results support practical black-box assessment using the prespecified scale and mean scores across three automata. Further empirical validation of the full TRACE test with its joint error bound remains future work. The single L3 case is blanching (F058) at 3B: state-set MCC is .6234, versus .5174 for one state and .5159 for answer-token features. It exceeds the text baseline despite the predictive value of word co-occurrence \citep{kang2023cooccurrence}.

\paragraph{External Assessment of Concept Levels.}
Independent studies identify both semantic categories and relations between actions and object properties in LLM representations. These structures make the L2/L3 distinction plausible: useful combinations need not outperform informative words. The levels measure additional predictive information, not how much a model knows.

Li et al.\ \citep{li2021implicit} recover changing object properties from BART and T5 representations. Word overlap alone does not explain their results, and changing the representations changes subsequent text generation. For blanching, combining information about heating and cooling \citep{nchfpBlanching} could therefore explain the observed L3 gain over keywords. The selected state set is unordered: this supports combination, not recovery of the action sequence.

Park et al.\ \citep{park2025geometry} identify category representations that generalize to held-out words, unlike shuffled word-vector assignments. This distinguishes meaningful categories from arbitrary groupings. Cheese can thus have coherent semantic structure while remaining recognizable from words such as \emph{Gouda}. Its L2 result fits this pattern: combinations help, but do not exceed strong lexical evidence. L2 need not indicate a less meaningful concept than L3.

RAVEL's selective interventions support meaningful information distributed across neural activations \citep{huang2024ravel}. Classifiers can also learn arbitrary word-label mappings \citep{hewitt2019control}, so this literature motivates the semantic interpretation without validating our assignments or thresholds.

The earlier northern German calibration reported five L3 cases, including Hamburg--L\"uneburg commuting and university relations. It assessed proposition polarity under a different post-hoc rule and is not independent validation of the present scale.

\subsection{Theoretical Evaluation}
\label{sec:theoretical_evaluation}

Two results justify parts of the general TRACE test. First, compression preserves the observed token paths used in RQ1 and RQ2. Second, fixed statistical tests can bound incorrect conclusive decisions, addressing RQ3. This requires the joint intervals below, which were not used in V15.3. Neither result establishes the semantic meaning of a concept level.

\begin{theorem}[Structural correctness of ESM-LCD merging]
\label{thm:esm_lcd_correctness}
For a deterministic PTA, checking all required same-token successor merges before applying them together produces a deterministic automaton that preserves every PTA transition. A rejected merge leaves the automaton unchanged.
\end{theorem}

\begin{proof}
An accepted merge joins every successor pair needed to retain one successor per state and token. A failed check applies none of these joins. Induction over accepted merges therefore preserves determinism. Map each original PTA state to its merged group. Every original transition induces a transition with the same token between these groups, so every observed token path remains a path.
\end{proof}

Statistical error control must account for linked answers. Source-question links and identical answer texts join observations into groups. For paired AUC, comparisons sharing answers or source-question families are joined, including indirect links. Sensitivity, specificity, AUC, and Jaccard average their within-group contributions with equal group weights. MCC uses sensitivity and specificity with equal total weight for the two reference classes.

Let \(\ell\) index the fixed basic estimates across all model--concept pairs and \(f\) their observation groups. Group contribution \(Z_{f\ell}\in[0,1]\) has fixed weight \(w_{f\ell}\geq0\), with \(\sum_f w_{f\ell}=1\). Assume groups are independent for each estimate. Concept \(c\)'s error share \(\eta_c\) is divided equally across LLMs and then across their reserved sensitivity, specificity, AUC, and Jaccard estimates. Unused estimates retain their shares. Denote the resulting shares by \(\varepsilon_\ell>0\), with \(\sum_\ell\varepsilon_\ell\leq\eta\).

For weighted mean \(\widehat\mu_\ell\), expected mean \(\mu_\ell\), and interval half-width \(r_\ell\), Hoeffding's inequality \citep{hoeffding1963probability} gives
\begin{equation}
\begin{aligned}
\widehat\mu_\ell&=\sum_f w_{f\ell}Z_{f\ell},\\
r_\ell&=\sqrt{\frac{\ln(2/\varepsilon_\ell)}{2}\sum_f w_{f\ell}^2},\\
\Pr\bigl(|\widehat\mu_\ell-\mu_\ell|>r_\ell\bigr)&\leq\varepsilon_\ell.
\end{aligned}
\label{eq:main_confidence}
\end{equation}
Here \(\Pr\) denotes probability. Intervals are clipped to \([0,1]\). Conservative MCC bounds enclose every MCC value allowed by the sensitivity and specificity intervals. A gain's lower bound subtracts the comparator's upper MCC bound from the path classifier's lower bound. An undefined denominator cannot establish success. These bounds can leave small gains undecided despite many answers, because precision depends on independent groups.

\begin{theorem}[Error control for held-out behavioral criteria]
\label{thm:rq3_error}
Fix eligible classifiers, an automatic reference-labeling procedure, all model--concept pairs, and error shares \(\eta_c>0\) for concepts \(c\), with total \(\sum_c\eta_c\leq\eta\). Conditional on a sampling and labeling design that does not use TRACE scores and has fixed group weights, assume observation groups are independent for each basic estimate as above. If the intervals follow Equation~\eqref{eq:main_confidence}, the probability of any incorrect conclusive result for the covered performance criteria measured against these reference labels is at most \(\eta\).
\end{theorem}

\begin{proof}
By the union bound, the probability that any basic interval misses its expected mean is at most \(\sum_\ell\varepsilon_\ell\leq\eta\). When all intervals cover, conservative derived bounds also cover. A lower bound reaching a threshold supports a true criterion, and an upper bound below it establishes a true failure. An incorrect conclusive result therefore requires failure of simultaneous coverage.
\end{proof}

The first result preserves observed token paths, not meaning or token probabilities. The second does not bound reference-label errors, certify adaptive state merges, or provide a population guarantee for the fixed control texts. Missingness that depends on answer content can invalidate the sampling assumptions.

\section{Conclusion}
\label{sec:conclusion}

\paragraph{RQ1: Concept information in few states.}
The results support concept recognition from at most four automaton states, without access to internal LLM states.

\paragraph{RQ2: Benefits of combination and order.}
Combining states improves recognition over individual states. Short ordered patterns also outperform shuffled traces, showing that local order adds information beyond state counts.

\paragraph{RQ3: Practical graded assessment.}
The results support the practical black-box component of RQ3. The prespecified scale assigns 59 cases to L1, 140 to L2, and one to L3 as their highest level.

\paragraph{Future Work.}
The next step is independent validation of the L1--L3 definitions and thresholds beyond the two campaigns. Human-checked tests should preserve meaning while changing wording, or change concept content with similar wording \citep{ribeiro2020checklist}. Probes, classifiers trained on internal LLM activations, should predict the same concepts and be compared with matched random-label tasks to detect memorization \citep{hewitt2019control}. Targeted activation changes could test effects on concept-related outputs while preserving unrelated content \citep{huang2024ravel}.

Further experiments should test LLMs beyond 8B, other model families and domains, and unrestricted whole-path classifiers. Verified answer labels and independently sampled groups are needed to assess semantic recognition and statistical reliability. The complete TRACE criteria also need validation under their joint error bound.

Long runtimes limited this study to two large campaigns. The estimated energy use for development, failed runs, inference, and training equals 130 days of one A100-equipped system at 0.5 kW. With 20\% infrastructure overhead and 0.35 kg CO$_2$/kWh, this gives about 0.7 tonnes of CO$_2$ (scenario range 0.3--1.5 tonnes). This is an energy-based estimate, not measured GPU runtime, and excludes external model pretraining and hardware manufacture.

\paragraph{Reproducibility.}
Code, experiment settings, and stored results
\ifdefined\submissionbuild
support reproducing the level assignments. The link is omitted to preserve anonymity and will be included in the final version.
\else
for reproducing the level assignments are available at \url{https://github.com/ollini42/research-artifacts/tree/main/TRACE-2026}.
\fi


\subsection*{GenAI Usage Disclosure}
During the preparation of this work the authors used OpenAI's ChatGPT and Codex in order to translate texts, discuss concepts and fine-tune the readability of the manuscript and to support the development and review of research code. After using this tool/service, the authors reviewed and edited the content as needed and take full responsibility for the content of the published article.

\end{document}